\documentclass[letterpaper]{article} 
\usepackage{aaai2027}  
\usepackage[hyphens]{url}  
\usepackage{graphicx} 
\usepackage{natbib}  
\usepackage{caption} 
\usepackage{booktabs}
\usepackage{multirow}
\usepackage{amsmath}
\usepackage{amssymb}
\usepackage{array}

\title{SecondLook: Post-Hoc Self-Verification of Radiology Reports Generated by Vision-Language Models}
\author{
    Shrinidhi Sridhar\textsuperscript{\rm 1},
    Adinath Madhavrao Dukre\textsuperscript{\rm 2},
    Imran Razzak\textsuperscript{\rm 2}
}
\affiliations{
    \textsuperscript{\rm 1}MIE-SPPU Institute of Higher Education, Doha, Qatar\\
    \textsuperscript{\rm 2}Mohamed bin Zayed University of Artificial Intelligence, Abu Dhabi, UAE}

\begin{document}

\maketitle

\begin{abstract}
Large vision-language models (LVLMs) often report findings unsupported by the reference report. Decoding methods counter this by contrasting the real and a perturbed image during generation, but we find this contrast is at chance at the word naming the finding (AUROC 0.53) and stronger at preceding qualifiers such as ``mild'' (0.66). Therefore, we propose SecondLook, which verifies each affirmed finding after generation using three signals from the same model: its track record on that finding type, a fresh-context yes/no re-check, and its writing uncertainty, combined on about 1{,}000 labelled reports. Measured over all findings, it lowers MedGemma's unsupported-finding rate on IU-Xray from 51.9\% to 43.4\%, by 5.5--8.5 points on top of five decoders, at a recall cost of at most 0.6 points; on CheXpert Plus, reductions are significant on four of five decoders (0.9--1.5 points). Most of this gain comes from targeting finding types the model often gets wrong: SecondLook outperforms uniform random deletion, but random deletion within the same finding types comes close, and the re-check and uncertainty mainly decide which claims within a type are removed. At an equal number of deletions, it matches sampling-consistency filtering without extra generation.
\end{abstract}

\section{Introduction}
\label{sec:intro}

Medical Large Vision-Language Models (LVLMs) hold significant potential for advancing clinical AI \citep{van2024largevisuallanguagemodels, li2023llava, tu2023generalistbiomedicalai}, including automated radiology report generation \citep{ye2025multimodallargelanguagemodels}. Their deployment in real-world clinical settings remains limited due to hallucinations, which refer to clinically plausible outputs that are not visually grounded \citep{kim2025medicalhallucinationsfoundationmodels, 10.1145/3571730}. This risks patient safety via misdiagnosis and inappropriate treatments \citep{zhu-etal-2025-trust, VCD}. In report generation, a frequent cause is language-prior dominance, where learned textual associations override visual evidence, producing false-positive findings \citep{bukkapatnam-2026-hallutrace}. In our experiments, about half of the abnormal findings in reports generated by MedGemma \citep{sellergren2025medgemma} on IU-Xray \citep{demner2016preparing} are not supported by the reference report.

Training-based remedies such as preference optimization \citep{zhu2025mmedpoaligningmedicalvisionlanguage}, feature distillation \citep{chang2025enhancingmedicallargevisionlanguage}, and retrieval-augmented generation \citep{chu2025reducing}, are effective but require costly parameter updates. Training-free decoding methods instead act at every step: they contrast the original image with a perturbed one \citep{VCD}, the final layer with earlier layers \citep{chuang2024doladecodingcontrastinglayers}, or the model with an expert classifier's predictions \citep{zhang2025ccdmitigatinghallucinationsradiology}, or penalize over-trust in attention \citep{huang2024operaalleviatinghallucinationmultimodal}. Medical variants re-weight tokens by their image dependence \citep{kolli2026vgs} or focus the contrast on clinically relevant regions \citep{liang2026anatomical}. All of these act on the token being generated. Post-hoc methods check a finished report, but require several additional sampled reports \citep{pmlr-v259-zhang25c}, or an external model \citep{yin2024woodpecker, heiman2025factchexcker}.

In this study, we show that decoding-time contrast is weakly informative at the word where it acts. By teacher-forcing MedGemma's reports with a real and a noised image, we find that the image evidence for a finding arrives \textit{before} the finding is named. At the finding word itself, where decoding-time methods act, the contrast separates supported from unsupported findings only at chance (AUROC $= 0.53$), whereas at a qualifier before it, such as ``mild'' or ``enlarged'', it reaches $0.66$. Because the qualifier is written before the finding, a check after generation can use the whole claim at once. This analysis motivates \emph{when} to check rather than \emph{what} to measure: SecondLook does not reuse image contrast, but checks complete findings with signals that are available once the report is finished. 

Therefore, we propose \textbf{SecondLook}, which re-checks each generated finding with three signals from the generating model: its track record on that finding type, a fresh-context yes/no re-check, and its uncertainty while writing the finding. Our contributions:
\begin{itemize}
    \item We locate where image dependence peaks during report generation, explaining why decoding-time contrast discriminates poorly at the finding word.
    \item We propose \textbf{SecondLook}, which requires no training of the LVLM, no extra model or generation, and can be applied on top of any decoding method.
    \item We evaluate SecondLook on two datasets and three LVLMs, reducing unsupported findings by up to $8.5$ percentage points across five decoders; on the third model, an abstention rule fixed before test evaluation declines to edit. Most of the reduction comes from the finding-type track record, while the re-check and uncertainty mainly choose which claims within a type are removed. At an equal number of deletions, SecondLook matches our re-implementation of sampling-consistency filtering (RadFlag \citep{pmlr-v259-zhang25c}) without generating extra reports. 
\end{itemize}

 \begin{figure*}[t]
   \centering
   \includegraphics[width=0.9\textwidth]{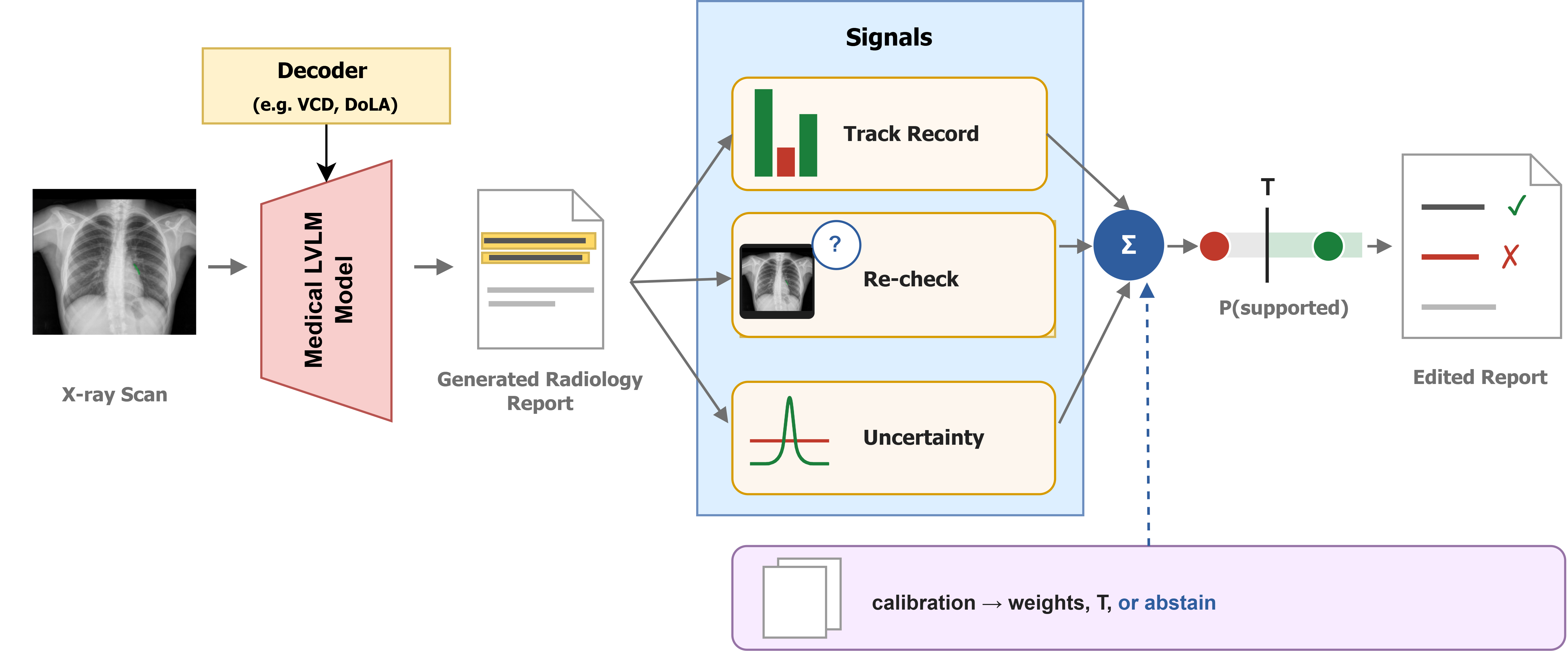}
   \caption{Overview of SecondLook. After an LVLM generates a report, each affirmed finding (yellow) is evaluated using the three signals from the same model. Findings with a calibrated support probability below $T$ are removed.}
   \label{fig:overview}
   \end{figure*}

\section{Methodology}

\textbf{SecondLook} lets an LVLM generate a report with any decoder, re-checks each abnormal finding using only evidence from the same model, and removes findings judged unsupported (Fig.~\ref{fig:overview}). 

\subsection{Claim Extraction}
\label{sec:extract}

In each report, a rule-based extractor identifies the abnormal findings. It covers 19 types of findings divided into two groups:
\begin{itemize}
    \item \textbf{Common Findings (12)}: Effusion, pneumothorax, opacity (including consolidation and pneumonia), atelectasis, edema, cardiomegaly, nodule or mass, fracture, interstitial markings, vascular congestion, calcified granuloma, and degenerative spine changes. The first eight correspond to CheXpert labels, and the remaining four appear frequently in IU-Xray reports \citep{chexpert, demner2016preparing}.
    \item \textbf{Frequent False-positive types (7)}: Surgical material, lines and tubes, calcification, scoliosis, emphysema, hilar prominence, and elevated hemidiaphragm. These were added after examining MedGemma's most frequent false positives on the IU-Xray calibration split.
\end{itemize}
Altogether, the 19 types cover approximately 30\% of RadGraph false positives on IU-Xray and 17--24\% on CheXpert Plus.
Each clause containing a finding is assigned one of four labels:
\begin{itemize}
    \item \textbf{Affirmed}: A clause that states the finding as present and contains none of the cues from the other three labels (e.g.\ ``There is mild opacity in the right lower lobe'').
    \item \textbf{Negated}: A clause that contains a negation cue (no, not, without, negative, normal, clear, unremarkable, free, resolved). Negation carries over to the following clauses of the same sentence that have no verb of their own (from a fixed verb list), so all three findings in ``no effusion, pneumothorax, or consolidation'' are negated. Words such as ``but'', ``however'' or ``although'' stop this carry-over.
    \item \textbf{Borderline}: A clause where the finding is described as being at the edge of normal (borderline, upper limits of normal, top normal, high normal), e.g.\ ``heart size is at the upper limits of normal''.
    \item \textbf{Differential}: A clause where the finding appears only after a speculative cue (could be due to, such as, including, rule out, differential), e.g.\ ``rule out pneumonia''. This is mentioned only as a possibility and not stated as present.
\end{itemize}
Negation takes priority when multiple labels apply. Clauses are split at commas, and only affirmed claims are passed to SecondLook. 
The extraction rules were developed using the IU-Xray calibration split and are kept frozen across all datasets and models. Among the covered types, about two-thirds of MedGemma's claims are unsupported. For calibration, the same extractor is run on the reference: a claim is supported if the reference affirms the same or an equivalent finding (nodule/granuloma, opacity/atelectasis), unsupported if it does not mention or negates it, and excluded if it is only borderline or differential.

\subsection{Evidence from the Model Itself}
\label{sec:signals}

For each affirmed claim, SecondLook obtains three signals from the same model. 
\begin{itemize}
    \item \textbf{Track Record} $r_g$: Measures how often the model's claims of type $g$ are supported by the reference reports. It is calculated as the proportion of calibration claims of type $g$ that are supported. For finding types with fewer examples, the estimate is adjusted towards the model's overall support rate.
    \item \textbf{Re-check} $\bar p$: Measures whether the model identifies the finding when the image is shown without the original report. In a fresh context, the model is asked 3 to 5 fixed yes/no questions about the finding type. Each gives $P(\text{yes})/(P(\text{yes})+P(\text{no}))$ for the first answer token, summed over case variants, from one forward pass; $\bar p$ is their mean. A label-free bias filter removes any phrasing whose score exceeds 0.1 on either a black or a mid-grey image. It is applied to the phrasings of the types each model claims on calibration, removing 21 of the 57 tested for MedGemma and all 17 for LLaVA-Med. If no phrasing remains, the re-check is missing.
    \item \textbf{Uncertainty} $u$: Measures how uncertain the model was while generating the finding. It is the mean token entropy, normalized by $\log|V|$, over the first sentence that contains the finding, from one teacher-forced pass of the base model with the original image and prompt. It is computed only when a re-check phrasing is available; otherwise it is also missing.
\end{itemize}

\subsection{Calibrated Decision and Report Editing}
\label{sec:decide}

For a claim $c$ of a finding type $g$, SecondLook estimates
\begin{equation}
\begin{split}
P(\text{supported}\mid c) = \sigma\big(&w_0 + w_1\,\mathrm{logit}(r_g) + w_2\,\tilde p\\
&+ w_3\,\tilde u + w_4 m_p + w_5 m_u\big),
\end{split}
\end{equation}
where $\sigma(z) = 1/(1+e^{-z})$ is the logistic function, $r_g = (s_g + 2\bar r)/(n_g + 2)$ is the track record ($s_g$ of $n_g$ calibration claims of type $g$ supported, with two pseudo-claims at the overall rate $\bar r$ so that rare types do not get rates of 0 or 1), $\tilde p$ and $\tilde u$ are the re-check $\bar p$ and uncertainty $u$ standardized on calibration (set to 0 when missing), and $m_p, m_u$ are missing-value indicators (equal in practice, since both signals are missing together). We use logistic regression because its six weights can be fitted on a small calibration set and can be read directly (Table~\ref{tab:decision}). They are fitted separately for each setting with L2 regularization ($\lambda=1$) on its greedy calibration reports (about 1{,}000 labelled studies; 500 are sufficient, see Section~\ref{sec:when}).

The threshold $T$ is selected to maximize claim-level F1 of the deletion decisions, using cross-fitted calibration predictions (two-fold report-level splits, repeated 10 times), so that it is not tuned on the claims it is applied to. Within each training fold, $r_g$, $\bar r$ and the standardization statistics are recomputed. Computing $r_g$ leave-one-claim-out changes the fitted track-record weight ($0.86 \rightarrow 0.62$) but not test AUROC ($0.777$ vs.\ $0.780$) or the precision of deletion decisions ($85.6\%$ vs.\ $85.3\%$). The fit is applied unchanged to reports from other decoders. 

Any claim with $P(\text{supported})<T$ is removed from the report along with any dependent clause. SecondLook does not rewrite deleted findings as negations. A clause containing a retained affirmed finding is left unchanged, so 23--44\% of deletion decisions are not executed, depending on model and dataset; non-affirmed findings and those outside the 19 types do not protect a clause. $T$ and the deletion rate below refer to decisions, while all results are measured on the edited reports.

\textbf{Abstention rule.} Two rules are fixed before any test evaluation. If the re-check is unavailable or the combination does not beat the track record alone in cross-fitted calibration AUROC, only the track record is used. SecondLook then edits reports only if, at a 30\% deletion rate on calibration, the share of unsupported claims it removes is at least twice the share of supported claims it removes (random deletion gives $1\times$). Otherwise, the reports are left unchanged. The $2\times$ margin requires a clear advantage over random deletion before any edit is made, and the 0.1 bias-filter cutoff allows a question to answer ``yes'' to an empty image at most 10\% of the time; both are round values set by hand and not tuned on test data.

\section{Experimental Setup}

\textbf{Data.} IU-Xray (3{,}307 images) \citep{demner2016preparing} with fixed calibration and test splits of 992 reports each, one image per report. CheXpert Plus \citep{chexpert} with 1{,}000 calibration and 1{,}000 test studies (frontal view, one study per patient, findings section of at least 40 characters, $82\%$ anteroposterior). The findings section serves as the reference.

\textbf{Models and Decoders.} Our main backbone is MedGemma-4B-it \citep{sellergren2025medgemma}. We also evaluate LLaVA-Med v1.5 (Mistral-7B) \citep{li2023llava} and CheXagent-8B \citep{chen2024chexagent}. All models use the same prompt and generation settings (at most 256 new tokens, a repetition penalty of $1.25$, and no repeated 3-grams). SecondLook is applied on top of greedy decoding, VCD \citep{VCD}, DoLa \citep{chuang2024doladecodingcontrastinglayers}, OPERA (adapted to greedy search) \citep{huang2024operaalleviatinghallucinationmultimodal} and CCD \citep{zhang2025ccdmitigatinghallucinationsradiology}. All decoders are re-implemented in a shared adapter using their published hyperparameters. 

\textbf{Post-hoc Baselines.} Our re-implementation of RadFlag-style \citep{pmlr-v259-zhang25c} sampling consistency generates 5 additional reports (temperature $1.0$, top-$p$ $0.9$) and removes claims that appear in very few samples. Its threshold is selected on calibration data using the same claim-level F1 rule. It uses the same extractor and editor, so it is an in-scope comparison in which the methods differ only in their evidence. As an external baseline, we verify each claim using TorchXRayVision's DenseNet-121 trained on MIMIC-CXR \citep{cohen2022torchxrayvision}. We avoid the library's default weights as they were trained on IU-Xray and CheXpert images, which are also our evaluation datasets.

\textbf{Metrics.} We report finding-level Precision, Recall and F1, micro-averaged over the test set, from RadGraph observation entities asserted as present and matched by normalized head word (normal descriptors and cardiomegaly synonyms merged), along with CheXbert-14 micro-F1 \citep{xu2025radeval}. The unsupported-finding rate is $H = 1 - P$ (lower is better). Since deleting findings easily lowers $H$, we always report it alongside Recall and CheXbert-14. For the comparison with RadFlag, we also report the proportions of supported and unsupported claims removed by each method. Statistical significance is assessed using a paired bootstrap over reports (10,000 resamples).

\textbf{Implementation.} SecondLook adds $0.45$ seconds per report on a single A100, about $13\%$ of the greedy generation time. The generation prompt, extractor cues and re-check questions are given in Appendix~\ref{app:impl}; code is available at \url{https://github.com/coding-pumpkin/SecondLook}.

\section{Results and Discussion}
\label{sec:results}

\begin{table*}[t]
\centering
\small
\setlength{\tabcolsep}{4pt}
\begin{tabular}{llcccc@{\hspace{14pt}}cccc}
\toprule
 & & \multicolumn{4}{c}{\textbf{IU-Xray}} & \multicolumn{4}{c}{\textbf{CheXpert Plus}} \\
\cmidrule(lr){3-6}\cmidrule(lr){7-10}
\textbf{Model} & \textbf{Method} & R & F1 & $H\downarrow$ & $\Delta$ & R & F1 & $H\downarrow$ & $\Delta$ \\
\midrule
\multirow{10}{*}{MedGemma}
 & Greedy & \textbf{33.79} & 39.68 & 51.93 & -- & 14.35 & 17.62 & 77.17 & -- \\
 & \quad+SecondLook & 33.19 & 41.84$^\dagger$ & 43.41$^\dagger$ & $-$8.52 & 13.99 & 17.75 & 75.72$^\dagger$ & $-$1.46 \\
 & VCD & 33.49 & 41.49 & 45.49 & -- & \textbf{16.23} & 20.10 & 73.62 & -- \\
 & \quad+SecondLook & 33.16 & 43.44$^\dagger$ & 37.03$^\dagger$ & $-$8.47 & 15.79 & 19.84 & 73.33 & $-$0.30 \\
 & DoLa & 33.42 & 42.99 & 39.75 & -- & 15.79 & \textbf{20.34} & 71.40 & -- \\
 & \quad+SecondLook & 33.12 & 44.06$^\dagger$ & 34.23$^\dagger$ & $-$5.52 & 15.41 & 20.25 & \textbf{70.49}$^\dagger$ & $-$0.91 \\
 & OPERA & 33.16 & 43.76 & 35.65 & -- & 14.22 & 18.67 & 72.81 & -- \\
 & \quad+SecondLook & 32.86 & \textbf{45.05}$^\dagger$ & \textbf{28.40}$^\dagger$ & $-$7.25 & 13.84 & 18.58 & 71.76$^\dagger$ & $-$1.06 \\
 & CCD & 32.33 & 41.46 & 42.21 & -- & 13.76 & 18.43 & 72.11 & -- \\
 & \quad+SecondLook & 32.16 & 42.78$^\dagger$ & 36.14$^\dagger$ & $-$6.06 & 13.48 & 18.45 & 70.75$^\dagger$ & $-$1.36 \\
\midrule
\multirow{10}{*}{LLaVA-Med}
 & Greedy & 1.19 & 1.62 & 97.48 & -- & 3.95 & 5.78 & 89.23 & -- \\
 & \quad+SecondLook & 1.06 & 1.73 & 95.31$^\dagger$ & $-$2.18 & 3.91 & 5.79 & \textbf{88.89}$^\dagger$ & $-$0.34 \\
 & VCD & 4.14 & 4.30 & 95.54 & -- & 4.77 & 5.94 & 92.12 & -- \\
 & \quad+SecondLook & 3.68 & 5.30$^\dagger$ & \textbf{90.54}$^\dagger$ & $-$5.00 & 4.66 & 5.96 & 91.71$^\dagger$ & $-$0.41 \\
 & DoLa & 0.93 & 1.24 & 98.15 & -- & 4.99 & 6.52 & 90.61 & -- \\
 & \quad+SecondLook & 0.60 & 1.00 & 96.98$^\dagger$ & $-$1.17 & 4.95 & 6.55 & 90.36$^\dagger$ & $-$0.25 \\
 & OPERA & 0.50 & 0.63 & 99.15 & -- & 3.48 & 4.74 & 92.58 & -- \\
 & \quad+SecondLook & 0.27 & 0.41 & 99.06 & $-$0.09 & 3.27 & 4.56 & 92.48 & $-$0.10 \\
 & CCD & \textbf{7.26} & \textbf{5.90} & 95.03 & -- & \textbf{8.37} & 7.84 & 92.62 & -- \\
 & \quad+SecondLook & 4.97 & 5.61 & 93.56$^\dagger$ & $-$1.47 & 7.75 & \textbf{7.94} & 91.86$^\dagger$ & $-$0.77 \\
\bottomrule
\end{tabular}
\caption{Finding-level results (\%) on IU-Xray (992 test reports) and CheXpert Plus (1{,}000 test studies). $H = 1-P$: unsupported-finding rate; $\Delta$: change in $H$ from the same decoder, computed before rounding. Bold: best per column within each model. LLaVA-Med uses the track record only, since none of its re-check phrasings passes the bias filter. $^\dagger$\,$p<0.05$ vs.\ the same decoder (paired bootstrap, 10k resamples).}
\label{tab:main}
\end{table*}

\begin{table*}[t]
\centering
\small
\setlength{\tabcolsep}{4pt}
\begin{tabular}{llccccc@{\hspace{14pt}}ccccc}
\toprule
 & & \multicolumn{5}{c}{\textbf{IU-Xray}} & \multicolumn{5}{c}{\textbf{CheXpert Plus}} \\
\cmidrule(lr){3-7}\cmidrule(lr){8-12}
\textbf{Method} & \textbf{Extra gen.} & $H\downarrow$ & R & F1 & CXB & S$_{\mathrm{rem}}\downarrow$ & $H\downarrow$ & R & F1 & CXB & S$_{\mathrm{rem}}\downarrow$ \\
\midrule
Greedy & -- & 51.93 & \textbf{33.79} & 39.68 & 40.57 & -- & 77.17 & \textbf{14.35} & 17.62 & \textbf{42.72} & -- \\
\midrule
\multicolumn{12}{l}{\textit{Controls}} \\
\quad Random, uniform & 0 & 46.12 & 32.52 & 40.56 & 39.24 & 34.8$^\ast$ & 76.77 & 13.22 & 16.85 & 38.64 & 18.8$^\ast$ \\
\quad Random, per type & 0 & 43.98 & 33.05 & 41.58 & 42.36 & 20.6$^\ast$ & 75.82 & 13.97 & 17.71 & 41.93 & 6.1$^\ast$ \\
\multicolumn{12}{l}{\textit{Other post-hoc filters}} \\
\quad X-ray classifier & 0 (+CNN) & 51.91 & \textbf{33.79} & 39.69 & 40.67 & 0.0 & 77.15 & \textbf{14.35} & 17.63 & \textbf{42.72} & 0.1 \\
\quad Hidden-state probe$^\ddagger$ & 0 & 42.51$^\dagger$ & 33.36$^\dagger$ & 42.22$^\dagger$ & 44.84 & 15.9 & \textbf{74.87}$^\dagger$ & 13.63$^\dagger$ & 17.67 & 40.65 & 12.6 \\
\quad RadFlag-style & 5 reports & \textbf{41.45}$^\dagger$ & 33.02 & \textbf{42.23}$^\dagger$ & \textbf{45.48} & 25.3 & 76.37$^\dagger$ & 14.04 & 17.61 & 41.49 & 6.6 \\
\midrule
\textbf{SecondLook} & 0 & 43.41$^\dagger$ & 33.19 & 41.84$^\dagger$ & 44.34 & 15.9 & 75.72$^\dagger$ & 13.99 & \textbf{17.75} & 41.94 & 6.4 \\
\bottomrule
\end{tabular}
\caption{Post-hoc filtering results on MedGemma greedy reports. All methods share the extractor, editor and threshold rule. Random deletion removes the same number of claims as SecondLook, either uniformly or within the same finding types ($H$, R, F1 and CXB averaged over 30 runs). S$_{\mathrm{rem}}$: \% of supported claims removed. CXB: CheXbert-14 micro-F1. Extra gen.: additional reports generated. $^\ast$\,single draw (Section~\ref{sec:controls}). $^\ddagger$\,logistic regression on the hidden state at the finding word. $^\dagger$\,$p<0.05$ vs.\ greedy.}
\label{tab:posthoc}
\end{table*}

\begin{table*}[t]
\centering
\small
\setlength{\tabcolsep}{5pt}
\begin{tabular}{lccccc@{\hspace{14pt}}cccc}
\toprule
 & \multicolumn{5}{c}{\textbf{IU-Xray}} & \multicolumn{4}{c}{\textbf{CheXpert Plus}} \\
\cmidrule(lr){2-6}\cmidrule(lr){7-10}
\textbf{Signals} & Removed & $H\downarrow$ & CXB & S$_{\mathrm{rem}}\downarrow$ & Claim F1 & Removed & $H\downarrow$ & S$_{\mathrm{rem}}\downarrow$ & Claim F1 \\
\midrule
Track record & 167 & 46.78 & 41.87 & 11.1 & 54.2 & 244 & 75.75 & 6.1 & 72.2 \\
Re-check & 130 & 48.95 & 43.92 & 1.4 & 58.0 & 37 & -- & 0.1 & 70.7 \\
Uncertainty & 279 & 44.90 & 43.63 & 13.9 & 59.4 & 172 & -- & 6.1 & 70.1 \\
Track + re-check & 226 & 44.76 & 43.69 & 12.8 & 56.6 & 282 & -- & 7.0 & \textbf{72.6} \\
Track + uncertainty & 232 & 45.00 & 42.52 & 13.9 & 56.4 & 190 & -- & 4.5 & 71.7 \\
Re-check + uncertainty & 274 & 44.83 & \textbf{45.26} & 10.1 & \textbf{61.6} & 59 & 76.99 & 0.8 & 70.8 \\
\midrule
\textbf{All three (SecondLook)} & 288 & \textbf{43.41} & 44.34 & 15.9 & 58.7 & 262 & \textbf{75.72} & 6.4 & 72.5 \\
\bottomrule
\end{tabular}
\caption{Evidence ablation on MedGemma with greedy decoding. Each variant uses only the listed signals, with weights and thresholds refitted on calibration data. Removed indicates claims no longer present in the edited report. S$_{\mathrm{rem}}$ is the percentage of supported claims removed. Claim F1 is computed over the 841 labelled claims in the IU-Xray greedy test reports and 1{,}725 on CheXpert Plus. --: these edited reports were not scored with RadGraph. Variants delete different numbers of claims, so differences in $H$ partly reflect how much they delete.}
\label{tab:ablation}
\end{table*}

\begin{table*}[t]
\centering
\small
\setlength{\tabcolsep}{5pt}
\begin{tabular}{llcccccc@{\hspace{10pt}}c}
\toprule
\textbf{Model} & \textbf{Dataset} & \textbf{Filter} & \textbf{AUROC re-check} & \textbf{AUROC comb.} & \textbf{$w_2 : w_1$} & \textbf{Decision} & $\Delta H$ & $\Delta$\textbf{F1} \\
\midrule
MedGemma & IU-Xray & 36/57 & 0.71 & 0.74 & 0.66 : 0.86 & re-check + track & $-$8.52$^\dagger$ & $+$2.16$^\dagger$ \\
MedGemma & CheXpert Plus & 36/57 & 0.58 & 0.73 & 0.30 : 1.00 & mostly track & $-$1.46$^\dagger$ & $+$0.13 \\
LLaVA-Med & IU-Xray & 0/17 & 0.56$^\ast$ & 0.76 & -- & track only & $-$2.18$^\dagger$ & $+$0.11 \\
CheXagent & IU-Xray & 28/38 & 0.62 & 0.66 & -- & no edits & 0 & 0 \\
\bottomrule
\end{tabular}
\caption{Calibration results and intervention decisions for SecondLook. All decisions use calibration data only. Filter: the number of re-check questions that pass the blank-image bias filter. AUROC: cross-fitted calibration discrimination of supported vs.\ unsupported claims. $w_2 : w_1$: fitted re-check and track-record weights (re-check standardized, track record on the logit scale). CheXagent's greedy IU-Xray reports have $H = 69.1$, R $= 7.7$ and F1 $= 12.4$; it fails the calibration criterion ($1.6\times$ vs.\ $2\times$), so its reports are left unchanged; as a test-set check, deleting all its checkable claims would yield $\Delta H = -0.73$ (not significant) and $\Delta$F1 $= -1.22^\dagger$. $\Delta H$ and $\Delta$F1: greedy test reports. $^\ast$\,without bias filter. $^\dagger$ indicates $p<0.05$.}
\label{tab:decision}
\end{table*}

\begin{table}[t]
\centering
\small
\setlength{\tabcolsep}{3pt}
\begin{tabular}{lcc}
\toprule
\textbf{Position} & \textbf{VCD term} & \textbf{JSD} \\
\midrule
\multicolumn{3}{l}{\textit{All affirmed claims ($n=762$)}} \\
Finding word & 0.53 [.49, .58] & 0.55 [.51, .60] \\
Any word before it (max) & 0.63 [.59, .67] & 0.68 [.63, .71] \\
Whole sentence (max) & 0.63 [.58, .67] & 0.67 [.63, .71] \\
\midrule
\multicolumn{3}{l}{\textit{Claims with a qualifier ($n=495$)}} \\
Nearest qualifier & \textbf{0.66} [.61, .71] & \textbf{0.70} [.65, .75] \\
Qualifier, mean & 0.62 [.57, .67] & 0.69 [.64, .74] \\
Qualifier, max & 0.58 [.53, .64] & 0.66 [.61, .71] \\
Finding word & 0.56 [.50, .61] & 0.56 [.51, .62] \\
\bottomrule
\end{tabular}
\caption{Ability of the image-based signals to separate supported (260) from unsupported (502) affirmed claims on MedGemma's IU-Xray calibration set. AUROC with 95\% bootstrap CIs. VCD term: difference in the generated token's log probability under the original and noised images, as used by VCD. JSD: Jensen--Shannon divergence between the two next-word distributions. Each word is evaluated at its first token.}
\label{tab:diagnosis}
\end{table}

\begin{table}[t]
\centering
\small
\setlength{\tabcolsep}{4pt}
\begin{tabular}{lccccc}
\toprule
\textbf{Threshold} & \textbf{Decisions} & $H\downarrow$ & R & F1 & CXB \\
\midrule
Greedy & 0 & 51.93 & 33.79 & 39.68 & 40.57 \\
0.15 & 186 & 48.69 & 33.72 & 40.70 & 43.06 \\
0.20 & 281 & 46.10 & 33.49 & 41.31 & 43.71 \\
0.25 & 337 & 44.28 & 33.45 & 41.81 & 44.21 \\
\textbf{0.287} (cal.) & 374 & 43.41 & 33.19 & 41.84 & 44.34 \\
0.40 & 480 & 41.53 & 32.86 & 42.07 & 44.46 \\
0.50 & 584 & 37.16 & 32.46 & 42.81 & 44.15 \\
0.60 & 709 & 32.66 & 32.13 & 43.50 & 43.19 \\
\midrule
RadFlag-style (cal.) & 481 & 41.45 & 33.02 & 42.23 & 45.48 \\
\bottomrule
\end{tabular}
\caption{Operating points of SecondLook on MedGemma's greedy IU-Xray test reports. For analysis only; the deployed threshold is chosen on calibration. Decisions: claims marked for deletion. With nearly identical numbers of deletions (480 for SecondLook and 481 for RadFlag-style), both methods reach the same $H$ ($p = 0.92$).}
\label{tab:sweep}
\end{table}

\subsection{Why after generation?}
\label{sec:why}
On the 762 affirmed claims in the IU-Xray calibration split, we teacher-force MedGemma's reports with the original and a perturbed image and compare next-word distributions at every word's first token, where decoders decide.
At the finding word, where decoding-time contrast operates, the image signal barely separates supported from unsupported claims. VCD's contrast term achieves an AUROC of $0.53$ (95\% CI [0.49, 0.58]), while Jensen--Shannon divergence (JSD) reaches $0.55$ (Table~\ref{tab:diagnosis}). However, the signal is stronger at the nearest preceding qualifier. Among the 495 claims containing a qualifier, the VCD term reaches an AUROC of $0.66$ and JSD reaches $0.70$, compared with $0.56$ at the finding word in the same claims. Averaging or maximizing over qualifier tokens weakens VCD ($0.62$, $0.58$) but not JSD ($0.69$, $0.66$). 
Qualifier tokens show greater image dependence than pathology words overall, with mean JSD $0.34$ against $0.01$. In output probabilities, image evidence thus appears before the finding is named, where a contrast at the finding word cannot use it.
SecondLook does not reuse this contrast. It uses two post-hoc signals instead: the fresh re-check (AUROC $0.71$) and writing uncertainty ($0.72$), which are weakly correlated ($r = 0.23$). These are computed over claims with and without a qualifier, whereas the qualifier contrast ($0.66$--$0.70$) covers only the 495 claims that have one, so the two are not directly comparable. The re-check also depends on context, as including the original report in the prompt removes approximately two-thirds of its performance gain.

\subsection{SecondLook lowers the unsupported-finding rate across decoders}
\label{sec:main}
Table~\ref{tab:main} shows the results.
\begin{itemize}
    \item \textbf{MedGemma on IU-Xray.} SecondLook reduces $H$ by 5.5--8.5 percentage points across all five decoders (all $p < 0.0001$). F1 improves in every case ($+1.1$ to $+2.2$), with a recall loss of at most $0.6$ points. OPERA + SecondLook achieves the best overall result ($H = 28.4\%$, F1 $= 45.1\%$). With CCD, the newest clinical decoder, $H$ drops from $42.2\%$ to $36.1\%$.
    \item \textbf{MedGemma on CheXpert Plus.} $H$ decreases on all five decoders (0.3--1.5 points), significantly on four (all but VCD); F1 is unchanged. The smaller gains reflect two limitations. Only 17--24\% of CheXpert false positives fall in the 19 types, compared with about 30\% on IU-Xray. Moreover, re-check is less effective on this dataset (calibration AUROC $0.58$), so the fit leans more heavily on the track record.
    \item \textbf{LLaVA-Med.} None of its re-check questions passes the bias filter, so SecondLook uses only the track-record signal. $H$ decreases significantly for four of five decoders on both datasets, but absolute rates stay at 89--99\%, and F1 falls slightly with DoLa, OPERA and CCD on IU-Xray. Most of LLaVA-Med's errors are outside the finding types that SecondLook can check. Deleting all its checkable claims would lower $H$ further ($90.4$ vs.\ $95.3$ on IU-Xray). We report it as a weak-backbone case, not as evidence for the method.
\end{itemize}

\subsection{Does SecondLook choose the right claims?}
\label{sec:controls}
In all 30 draws on both datasets, uniform random deletion of the same number of claims produces a higher $H$ than SecondLook ($p = 0.03$; Table~\ref{tab:posthoc}), a modest advantage. Random deletion within the same finding types comes much closer. On IU-Xray, its 30-run mean ($H = 43.98$) accounts for 7.95 of the 8.52-point drop. In a single draw whose $H$ matches SecondLook's, it removes more supported claims ($20.6\%$ vs.\ $15.9\%$; the S$_{\mathrm{rem}}$ values in Table~\ref{tab:posthoc}) and lowers claim F1 by 5 points ($p < 0.001$). On CheXpert Plus it matches SecondLook ($H$ $75.8$ vs.\ $75.7$, $p = 0.13$). Thus, the finding type explains most of the reduction: on IU-Xray, the image and uncertainty signals select which claims within each type are removed, while on CheXpert Plus they make little difference. Deleting every checkable claim lowers $H$ to $36.5$ on IU-Xray, but costs $2.8$ points of recall and drops CheXbert-14 to $37.1$, against $44.3$ for SecondLook. This shows why $H$ alone cannot rank methods.

\subsection{Comparison with other post-hoc filters}
\label{sec:posthoc}
\textbf{Sampling consistency.} At their calibrated thresholds, the comparison with our RadFlag-style re-implementation is mixed. SecondLook achieves lower $H$ in three of four settings: MedGemma on CheXpert Plus ($-0.65$, $p = 0.007$), LLaVA-Med on IU-Xray ($-0.95$, $p = 0.02$) and LLaVA-Med on CheXpert Plus ($-0.48$, $p = 0.03$). In the main setting, MedGemma on IU-Xray, RadFlag-style reaches lower $H$ ($41.4$ vs.\ $43.4$), higher F1 and higher CheXbert, but removes more supported claims ($25.3\%$ vs.\ $15.9\%$, $p = 0.004$). Only at an equal number of deletion decisions are the methods indistinguishable ($H$ $41.5$ vs.\ $41.4$, $p = 0.92$), with overlapping hallucination--recall curves (Table~\ref{tab:sweep}). SecondLook's continuous score controls this trade-off: $T = 0.15$ gives $H = 48.7$ at recall $33.7$, and $T = 0.60$ gives $H = 32.7$ at recall $32.1$.

\textbf{X-ray classifier.} A DenseNet-121 chest X-ray classifier trained on MIMIC-CXR \citep{cohen2022torchxrayvision}, using the same claims, editing and calibration, provides almost no benefit on MedGemma. It covers only 11 of the 19 finding types, its labels do not match ours, and it separates MedGemma's correct from incorrect claims at AUROC $0.56$. Therefore, its calibrated threshold removes almost nothing ($H$ $-0.02$ on both datasets).

\textbf{Hidden-state probe.} A supervised probe on MedGemma's hidden states achieves higher calibration AUROC than SecondLook (AUROC $0.80$ vs.\ $0.74$). On IU-Xray it gives similar $H$ ($42.5$ vs.\ $43.4$, not significant) and higher claim F1 ($62.5$ vs.\ $58.7$, $p = 0.004$), while removing the same share of supported claims ($15.9\%$). On CheXpert Plus, it lowers $H$ further ($74.9$ vs.\ $75.7$) but removes twice as many supported claims ($12.6\%$ vs.\ $6.4\%$) and lowers CheXbert ($40.7$ vs.\ $41.9$) at equal claim F1. It requires model internals and a layer search, whereas SecondLook only uses output token probabilities, which most serving APIs expose, unlike hidden states. The probe uses the finding-word position, where VCD's contrast is at chance, so the hidden state holds support information that image contrast misses. Finding type alone accounts for part of this signal (AUROC $0.69$ on IU-Xray and $0.72$ on CheXpert Plus).

\begin{table*}[t]
\centering
\small
\setlength{\tabcolsep}{4pt}
\begin{tabular}{>{\raggedright\arraybackslash}p{2.4cm}>{\raggedright\arraybackslash}p{5.6cm}>{\raggedright\arraybackslash}p{5.0cm}>{\raggedright\arraybackslash}p{3.5cm}}
\toprule
\textbf{Case} & \textbf{Deleted sentence (generated)} & \textbf{Findings (reference)} & \textbf{Impression} \\
\midrule
Unsupported by both & ``There appears to be some calcification in the aortic arch vessels which may represent atherosclerosis.'' & ``The lungs are clear \dots\ The heart and mediastinum are normal.'' & ``No acute pulmonary disease.'' \\
\addlinespace
SecondLook error & ``\dots\ calcification in the aortic arch vessels as well as sternal wires which appear intact.'' & ``The patient is post aortic valve replacement. The XXXX sternotomy XXXX are intact.'' & ``No acute cardiopulmonary disease.'' \\
\addlinespace
Collateral deletion & ``\dots\ could represent atelectasis/scarring from prior surgery \dots\ surgical clips seen at the level of the diaphragm.'' & ``\dots\ subsegmental atelectasis.'' (no clips) & ``\dots\ minimal bibasilar atelectasis.'' \\
\bottomrule
\end{tabular}
\caption{Examples from the label check (MedGemma greedy, IU-Xray test). Each deleted claim is compared with the data's findings section and impression. ``Unsupported'' means absent from the reference report, not clinically incorrect. In the final example, deleting the unsupported claim ``surgical clips'' also removes the sentence containing ``atelectasis'', which is supported by the reference.}
\label{tab:labels}
\end{table*}

\subsection{When does looking again help?}
\label{sec:when}
\textbf{The three signals play different roles} (Table~\ref{tab:ablation}). On IU-Xray, the image re-check and writing uncertainty distinguish claims within each finding type. Alone, they achieve higher claim F1 than the full method ($61.6$ vs.\ $58.7$, $p = 0.01$) and remove fewer supported claims ($10.1\%$ vs.\ $15.9\%$). The track record further reduces $H$ by targeting finding types the model often gets wrong ($43.4$ vs.\ $44.8$, $p = 0.007$), at a cost of removing more supported claims. Claim F1 is maximized on decisions, and adding the track record deletes more, so the two variants are different operating points rather than one dominating the other. On CheXpert Plus, the re-check acts on few claims, and the track record alone matches the full method ($H$ $75.75$ vs.\ $75.72$, not significant). Because the variants delete different numbers of claims (130--288 on IU-Xray), differences in $H$ partly reflect how much each deletes. Threshold-free, finding type alone (the track record) reaches a cross-fitted calibration AUROC of $0.69$ on IU-Xray and $0.72$ on CheXpert Plus, against $0.74$ and $0.73$ for the full combination: the instance-level signals add discrimination mainly on IU-Xray.

\textbf{The calibration fit decides how much to look} (Table~\ref{tab:decision}). On IU-Xray, the fitted weights follow how well the model can see the finding. For MedGemma on IU-Xray, the re-check carries almost as much weight as the track record ($0.66$ vs.\ $0.86$). On CheXpert Plus, by contrast, the weight shifts to the track record ($0.30$ vs.\ $1.00$). For LLaVA-Med, all re-check questions exceed a $0.1$ yes-probability on a blank image, so only the track record is used. CheXagent fails the calibration criterion (it removes only $1.6\times$ the share of unsupported as of supported claims), so its reports are left unchanged; as a test-set check, deleting all its checkable claims would not lower $H$ ($-0.73$, n.s.) and lowers F1 ($-1.22$, $p < 0.05$). Looking again pays off when the model can see the finding; when it cannot, the track record alone removes the claims it is usually wrong about.

\textbf{How much calibration data?} On IU-Xray, 500 calibration reports match the full fit ($H = 43.6$ vs.\ $43.4$, mean of 5 draws), 250 keep most of the gain ($44.8$), and with 100 reports the threshold becomes unstable. On CheXpert Plus, 500 and 250 reports give $H = 75.9$ and $75.5$ (full fit $75.7$). A model fitted on IU-Xray and applied to CheXpert Plus without refitting reaches $H = 75.5$ (not significantly different from the in-domain fit).

\subsection{How reliable are the reference labels?}
\label{sec:labels}
Our labels rely only on the reference findings section. Therefore, we checked whether the deleted claims were supported by the impression. Of the 374 deletion decisions (288 executed), 320 concern claims unsupported by the findings section; only 11 of these ($3.4\%$) are affirmed in the impression. For example, a generated report mentions ``some calcification in the aortic arch vessels'', while the reference findings state ``the heart and mediastinum are normal'', and the impression states ``no acute pulmonary disease'' (Table~\ref{tab:labels}). 
The remaining $14\%$ of decisions (54 of 374) target findings supported by the reference, such as ``sternal wires which appear intact'' following sternotomy. These results measure agreement with the reference, not clinical correctness: a radiologist might consider the aortic calcification valid even though neither section mentions it. Conversely, deleting a correct finding that the reference omits is not counted as a loss in $H$ or recall. No radiologist reviewed the edits.

\section{Conclusion}
Decoding-time contrast is weakly informative where a finding is named, while the image evidence sits on the words before it. SecondLook therefore checks each affirmed finding after the report is complete, using only the generating model's track record, a fresh-context re-check and its writing uncertainty. It lowered the unsupported-finding rate on top of five decoders with little loss of recall, most clearly for MedGemma on IU-Xray; elsewhere the gains were small and came mainly from the finding-type track record, and the abstention rule left CheXagent unchanged. At an equal number of deletions, it matched sampling-consistency filtering without extra generation. 
\textbf{Limitations.} SecondLook needs about 500 labelled calibration reports per setting and covers 19 finding types (17--30\% of false positives). Seven of these types were chosen from MedGemma's IU-Xray calibration errors, which may favour that setting, and the track record drives most of the gain outside it. Labels use only the findings section. A hidden-state probe outperforms it at claim level on IU-Xray. The diagnosis is correlational: we do not intervene on where the contrast is applied. Deletion is not free: 14\% of deletion decisions target findings the reference supports, and clause-level editing can remove co-occurring findings. The same score could instead flag claims for radiologist review, but we evaluate only deletion. A learned extractor, MIMIC-CXR evaluation and a reader study are natural next steps.

\section*{Ethical Statement}
All experiments use publicly available, de-identified datasets (IU-Xray and CheXpert Plus) under their data use terms. No new patient data were collected. SecondLook is not clinically validated and can delete correct findings, so in practice it should flag claims for radiologist review rather than edit reports autonomously; this use was not evaluated here.

\appendix
\section{Implementation Details}
\label{app:impl}

\textbf{Generation prompt.} ``Write the findings section of a radiology report for this chest X-ray in 3 to 5 sentences.''

\textbf{Re-check prompt.} Each question is followed by `` Answer only yes or no.'' and asked with the image alone. The bias filter uses $896\times896$ images that are black (RGB 0) or mid-grey (RGB 128); a phrasing is kept only if its yes-score is at most 0.1 on both.

\textbf{Extractor cues.} Text is lower-cased and split into sentences and then into clauses at commas. Negation cues: no, without, negative, not, normal, clear, unremarkable, free, resolved. Borderline cues: upper limit(s) of normal, borderline, top (of) normal, upper normal, high normal. Differential cues: could be due to, due to various, such as, including, rule out, differential, may not represent. Verbs that stop negation carry-over: is, are, appear(s), seen, noted, show(s), demonstrat*, present. Contrast words that reset carry-over: but, however, although. A clause starting with which, that, suggesting, likely, possibly, probably, could, may, might, consistent with or representing is removed together with a deleted preceding clause.

\begin{table*}[t]
\centering
\small
\setlength{\tabcolsep}{4pt}
\begin{tabular}{>{\raggedright\arraybackslash}p{2.3cm}>{\raggedright\arraybackslash}p{6.4cm}>{\raggedright\arraybackslash}p{7.6cm}}
\toprule
\textbf{Type} & \textbf{Keywords (substring match)} & \textbf{Example re-check question (number of phrasings)} \\
\midrule
Effusion & effusion & Is there a pleural effusion in this chest X-ray? (3) \\
Pneumothorax & pneumothora & Is there a pneumothorax in this chest X-ray? (3) \\
Opacity & opacit, consolidat, airspace, infiltrat, pneumonia & Is there consolidation in the lungs on this chest X-ray? (5) \\
Atelectasis & atelecta & Is there atelectasis in this chest X-ray? (3) \\
Edema & edema & Is there pulmonary edema in this chest X-ray? (3) \\
Interstitial & interstitial, reticular & Are there increased interstitial markings in this chest X-ray? (3) \\
Congestion & congestion, vascular engorgement, cephalization & Is there pulmonary vascular congestion in this chest X-ray? (3) \\
Cardiomegaly & cardiomegaly; or enlarg / borderline cue with heart, cardiac, cardiomediastinal & Is the heart enlarged in this chest X-ray? (3) \\
Nodule & nodul, mass & Is there a lung nodule or mass in this chest X-ray? (3) \\
Fracture & fractur & Is there a fracture in this chest X-ray? (3) \\
Granuloma & granulom, calcified nodule & Is there a calcified granuloma in this chest X-ray? (3) \\
Degenerative & degenerat, spondyl, osteophyt & Are there degenerative changes of the spine in this chest X-ray? (3) \\
Surgical & surgical clip, clips, sternal wire, wires, sternotomy, hardware, fixation, foreign body, metallic, radiopaque & Does this radiograph show surgical hardware or a metallic foreign body? (3) \\
Lines & catheter, picc, central line, venous line, port-a-cath, pacemaker, enteric/endotracheal/chest/feeding/ng tube & Is there a catheter, line or tube visible on this chest X-ray? (3) \\
Calcification & calcification, calcified aort, atherosclero & Is there calcification of the aorta on this chest X-ray? (3) \\
Scoliosis & scolio, curvature of the spine, spinal curvature & Is there scoliosis on this chest X-ray? (3) \\
Emphysema & emphysema, hyperinflat, hyperexpan, flattened diaphragm, flattening of the & Are the lungs hyperinflated on this chest X-ray? (3) \\
Hilar & hilar, hilum, hila; with prominen, enlarg, fullness, adenopathy, mass or bulk & Are the hila enlarged or prominent on this chest X-ray? (3) \\
Hemidiaphragm & elevat with diaphragm & Is one of the hemidiaphragms elevated on this chest X-ray? (3) \\
\bottomrule
\end{tabular}
\caption{The 19 finding types: keywords used by the extractor and one example of the fixed re-check questions (all 59 phrasings are in the code).}
\label{tab:types}
\end{table*}

\bibliography{aaai2027}


\end{document}